\documentclass[11pt,a4paper]{article}
\usepackage[a4paper,left=30mm,right=30mm,top=24mm,bottom=23mm,
  headheight=12pt,headsep=10pt]{geometry}
\usepackage{amsmath,fontspec,unicode-math}
\newcommand{\latosemibold}{\sffamily\fontseries{sb}\selectfont}
\newcommand{\latomedium}{\sffamily\fontseries{mb}\selectfont}
\renewcommand{\normalsize}{\fontsize{10.5}{14.5}\selectfont
  \abovedisplayskip=8pt plus 2pt minus 2pt
  \belowdisplayskip=8pt plus 2pt minus 2pt
  \abovedisplayshortskip=5pt\belowdisplayshortskip=6pt}
\normalsize
\DeclareMathSizes{10.5}{10.5}{8.2}{8}
\DeclareMathSizes{9}{9}{8}{8}

\usepackage[table]{xcolor}
\definecolor{ink}{HTML}{151515}
\definecolor{inktwo}{HTML}{626262}
\definecolor{inkthree}{HTML}{767676}
\definecolor{rule}{HTML}{E3E3E3}
\definecolor{rulestrong}{HTML}{B6B6B6}
\definecolor{panel}{HTML}{F5F5F5}
\definecolor{brand}{HTML}{151515}
\definecolor{accent}{HTML}{151515}
\definecolor{accenttext}{HTML}{151515}
\definecolor{accentmid}{HTML}{8A8A8A}
\definecolor{accentbg}{HTML}{EDEDED}
\definecolor{warm}{HTML}{151515}
\definecolor{warmtext}{HTML}{151515}
\definecolor{base}{HTML}{A6A6A6}
\colorlet{muted}{inkthree}
\colorlet{sone}{accent}
\colorlet{stwo}{inkthree}
\colorlet{gridc}{rule}
\colorlet{axisc}{rulestrong}
\colorlet{reportblue}{accenttext}
\colorlet{ruleblue}{rulestrong}
\colorlet{inkgray}{inkthree}
\colorlet{panelblue}{panel}

\usepackage{graphicx,array,tabularx,booktabs}
\usepackage{float,flafter,needspace,enumitem,titlesec,fancyhdr,microtype}
\usepackage{ragged2e}
\usepackage{tcolorbox}
\tcbuselibrary{raster,skins,breakable}
\usepackage{tikz}
\usetikzlibrary{arrows.meta,decorations.pathreplacing}
\usepackage{caption}
\DeclareCaptionFont{reportcaption}{\sffamily\fontsize{8.8}{11.6}\selectfont\color{inktwo}}
\DeclareCaptionType{reportvideo}[Video][List of Videos]
\usepackage[numbers,sort&compress]{natbib}
\usepackage[hyphens]{url}
\usepackage[colorlinks,linkcolor=inktwo,citecolor=inktwo,urlcolor=inktwo,bookmarksnumbered,
  pdftitle={Bringing pi0.5 to 60 Hz},
  pdfauthor={WUJI Technology},
  pdfsubject={Real-Time Inference for Dynamic Dexterous Manipulation},
  pdflang={en}]{hyperref}
\AtBeginDocument{\color{ink}}

\titleformat{\section}{\sffamily\bfseries\fontsize{14}{17}\selectfont\color{ink}}
  {\textcolor{inkthree}{\thesection}}{0.7em}{}
\titleformat{\subsection}{\latosemibold\fontsize{11.5}{14}\selectfont\color{ink}}
  {\textcolor{inkthree}{\thesubsection}}{0.7em}{}
\titlespacing*{\section}{0pt}{14pt plus 3pt minus 2pt}{5pt}
\titlespacing*{\subsection}{0pt}{10pt plus 2pt minus 2pt}{4pt}

\AddToHook{cmd/section/before}{\par\Needspace{5\baselineskip}}
\AddToHook{cmd/subsection/before}{\par\Needspace{5\baselineskip}}

\titleformat{\paragraph}[block]{\normalfont\normalsize\bfseries}{\theparagraph}{1em}{}
\titlespacing*{\paragraph}{0pt}{6pt plus 1pt}{1pt}

\setlist{leftmargin=*,itemsep=3pt,topsep=3pt,parsep=0pt,partopsep=0pt}
\setlist[itemize]{leftmargin=1.4em,label={\textcolor{inkthree}{\textbullet}}}
\newlist{contrib}{enumerate}{1}
\setlist[contrib]{before=\raggedright,align=left,leftmargin=25pt,labelwidth=19pt,labelsep=6pt,
  label={\sffamily\bfseries\fontsize{9}{11}\selectfont\textcolor{accenttext}{C\arabic*}}}

\newcommand{\wujilogo}[1]{\raisebox{\dimexpr.5\fontcharht\font`H-.5\height\relax}[0pt][0pt]{%
  \includegraphics[height=#1]{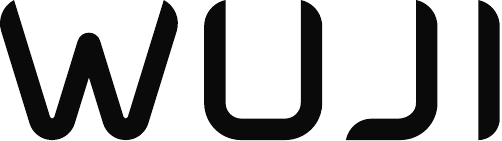}}}
\newcommand{\runningfont}{\sffamily\fontsize{8.2}{10}\selectfont\color{inkthree}}
\newcommand{\coverlabel}{\sffamily\bfseries\fontsize{8.2}{10}\selectfont
  \addfontfeature{LetterSpace=9}\color{accenttext}}
\newcommand{\coversection}[1]{%
  \noindent\hyperref[#1]{%
    \makebox[8mm][l]{{\coverlabel\color{inkthree}\ref*{#1}}}%
    {\latosemibold\fontsize{11.5}{14}\selectfont\textcolor{ink}{\nameref*{#1}}}}\par
  \vspace{2pt}}
\newenvironment{sectionlead}{\par\begingroup\fontsize{12.5}{17}\selectfont\raggedright}
  {\par\endgroup\nobreak\vspace{7pt}{\color{rule}\hrule height 0.6pt}\nobreak\vspace{6pt}}

\NewCommandCopy{\reportmathcheck}{\check}
\renewcommand{\check}[1]{\ifmmode\reportmathcheck{#1}\else
  {\sffamily\bfseries\fontsize{8.5}{11}\selectfont\textcolor{warmtext}{[CHECK: #1]}}\fi}

\newenvironment{metricgrid}[1]{%
  \par\noindent\begin{minipage}{\linewidth}%
  \begin{tcbraster}[raster columns=#1,raster equal height=rows,
    raster column skip=9pt,raster before skip=4pt,raster after skip=7pt]%
}{\end{tcbraster}\end{minipage}\par}
\newcommand{\metriccard}[4][]{%
  \begin{tcolorbox}[enhanced,frame hidden,interior hidden,sharp corners,boxrule=0pt,
    borderline north={1.5pt}{0pt}{brand},boxsep=0pt,left=0pt,right=0pt,top=5pt,bottom=2pt,
    colupper=ink,fontupper=\sffamily]
    \raggedright\setlength{\parskip}{0pt}%
    {\bfseries\fontsize{7.8}{9.5}\selectfont\addfontfeature{LetterSpace=8}\MakeUppercase{#2}\par}%
    \vspace{3pt}{\bfseries\fontsize{19.5}{22}\selectfont\strut #3\par}%
    \vspace{2pt}{\fontsize{8.7}{11.3}\selectfont\color{inktwo}#4\par}%
    \if\relax\detokenize{#1}\relax\else
      \vspace{3pt}{\fontsize{8.2}{10.5}\selectfont\color{inkthree}#1\par}%
    \fi
  \end{tcolorbox}}
\newcommand{\keynum}[4]{\metriccard[#4]{#1}{#2}{#3}}
\newcommand{\resultcard}[4]{\metriccard[#4]{#1}{#2}{#3}}
\NewDocumentCommand{\demometric}{m m m O{}}{\metriccard[#4]{#1}{#2}{#3}}

\definecolor{revbg}{HTML}{FFF3CD}

\definecolor{revbgred}{HTML}{FFD0D0}

\usepackage{soul}
\sethlcolor{revbg}

\newtcolorbox{revblock}{breakable,enhanced jigsaw,
  colback=revbg,colframe=revbg,boxrule=0pt,arc=0pt,
  boxsep=0pt,left=0pt,right=0pt,top=0pt,bottom=0pt,
  before skip=0pt,after skip=0pt}

\newif\ifreviewlines
\reviewlinesfalse
\ifreviewlines
  \usepackage[pagewise]{lineno}
  
\fi

\newcommand{\figref}[1]{\hyperref[#1]{Figure~\ref*{#1}}}
\newcommand{\tabref}[1]{\hyperref[#1]{Table~\ref*{#1}}}
\newcommand{\secref}[1]{\hyperref[#1]{Section~\ref*{#1}}}

\newcommand{\constraintlabel}[1]{{\sffamily\fontsize{8.5}{11}\selectfont\color{inktwo}#1}}
\newcommand{\tablefont}{\sffamily\addfontfeature{Numbers={Lining,Monospaced}}%
  \fontsize{8.7}{11.4}\selectfont\color{ink}\renewcommand{\arraystretch}{1.18}%
  \setlength{\tabcolsep}{4pt}\setlength{\heavyrulewidth}{0.8pt}\setlength{\lightrulewidth}{0.45pt}}
\newcommand{\thead}[1]{\leavevmode{\latosemibold\color{inktwo}#1}}
\newcommand{\reporttoprule}{\arrayrulecolor{rulestrong}\toprule}
\newcommand{\reportmidrule}{\arrayrulecolor{rule}\midrule}
\newcommand{\reportbottomrule}{\arrayrulecolor{rulestrong}\bottomrule}
\newcolumntype{L}[1]{>{\raggedright\arraybackslash}p{#1}}
\newcolumntype{Y}{>{\raggedright\arraybackslash}X}
\newenvironment{reporttable}[2]{%
  \par\addvspace{6pt}\noindent\begin{minipage}{\linewidth}%
  \tablefont\setlength{\parskip}{0pt}\captionsetup{hypcap=false}%
  \captionof{table}{#2}\label{#1}%
}{\end{minipage}\par\addvspace{5pt}}
\newcommand{\tablenote}[1]{\par\nointerlineskip\vspace{5pt}%
  {\sffamily\fontsize{8.2}{10.8}\selectfont\color{inkthree}\raggedright#1\par}}

\begin{document}

\begin{titlepage}
\setlength{\parskip}{0pt}
\vspace*{3mm}
{\coverlabel TECHNICAL REPORT\hfill\wujilogo{6mm}
  \par}
\vspace{9pt}
\raggedright{\sffamily\bfseries\fontsize{40}{43}\selectfont\addfontfeature{LetterSpace=-1.5}%
 Bringing π\raisebox{-0.20em}{\fontsize{23}{24}\selectfont 0.5} to 60~Hz\par}
\vspace{7pt}
\raggedright{\sffamily\fontsize{16.7}{21}\selectfont\color{inktwo}Real-Time Inference for Dynamic Dexterous Manipulation\par}
\vspace{9pt}
\raggedright{\latomedium\fontsize{10.5}{14}\selectfont WUJI Technology\par}
\vspace{3pt}
\raggedright{\sffamily\fontsize{9}{12}\selectfont\color{inktwo}December 2026\par}
\justifying
\vspace{12.5pt}
{\coverlabel ABSTRACT\par}
\vspace{6pt}

{\normalsize\setlength{\parindent}{0pt}\setlength{\parskip}{4pt}%
Responding quickly to changes in tasks and objectives is a core capability of physical intelligence. It requires a model that can run inference and replan quickly, and a control system with the bandwidth to execute the fast trajectories the model plans.

In this work, we bring \(\pi_{0.5}\), the most popular open-source vision--language--action model, to a 60~Hz replanning rate on an NVIDIA RTX~5090, a readily available edge inference device. This work focuses on supervised fine-tuning (SFT) and inference optimization of a pretrained \(\pi_{0.5}\) model. Real-time inference runs on a single consumer-grade GPU, without online training or distributed computing.

The main contributions are as follows:
\begin{enumerate}[label=\arabic*.,leftmargin=1.4em,itemsep=1.5pt,topsep=1.5pt]
\item Through optimizations to the model and the inference stack, we compress the end-to-end inference latency of \(\pi_{0.5}\) to P50~9.64~ms per call.
\item Sensors, model inference, and the controller are scheduled on a single fixed system clock, and a new inference request is issued every control period.
\item To increase the speed and bandwidth of the actuators, we develop a low-latency arm controller, used for data collection and for executing planned actions, with a P50 end-to-end tracking latency of 25.2~ms.
\end{enumerate}

We validate the architecture on a highly dynamic throw-and-catch task: on a humanoid dual-arm workstation equipped with WUJI Hand~2 dexterous hands (20-DoF), a policy trained with SFT alone achieves a 99.7\% success rate across 23,414 throws. The same architecture raises the execution rate of \(\pi_{0.5}\) to 60~Hz and lets the model perform highly dynamic dexterous manipulation.
\par}

\vspace{6pt}
\begin{metricgrid}{3}
\metriccard{Replanning Frequency}{60~plans/s}{Full policy replies\newline per second on the RTX~5090}
\metriccard[P99 9.95~ms]{Inference Latency}{9.64~ms}{P50 Rust round trip\newline on the robot}
\metriccard{Tracking Latency}{25.2~ms}{P50 End-to-end tracking latency\newline P99 33.7~ms}
\end{metricgrid}

\vfill
{\color{rule}\hrule height 0.6pt}
\vspace{5pt}
\coversection{sec:intro}
\coversection{sec:inference}
\coversection{sec:execution}
\coversection{sec:data}
\coversection{sec:demo}
\coversection{sec:conclusion}
\end{titlepage}

\setcounter{page}{2}
\ifreviewlines\linenumbers\fi
\section{Introduction}\label{sec:intro}

\begin{figure}[htbp]
\centering
\sffamily\fontsize{8.2}{10.4}\selectfont\color{inktwo}
\setlength{\tabcolsep}{0pt}
\newcommand{\throwframe}[1]{\includegraphics[width=\dimexpr(\linewidth-6pt)/3\relax]{figs/part3/throw_frame_#1.jpg}}
\begin{tabular}{@{}c@{\hspace{3pt}}c@{\hspace{3pt}}c@{}}
\throwframe{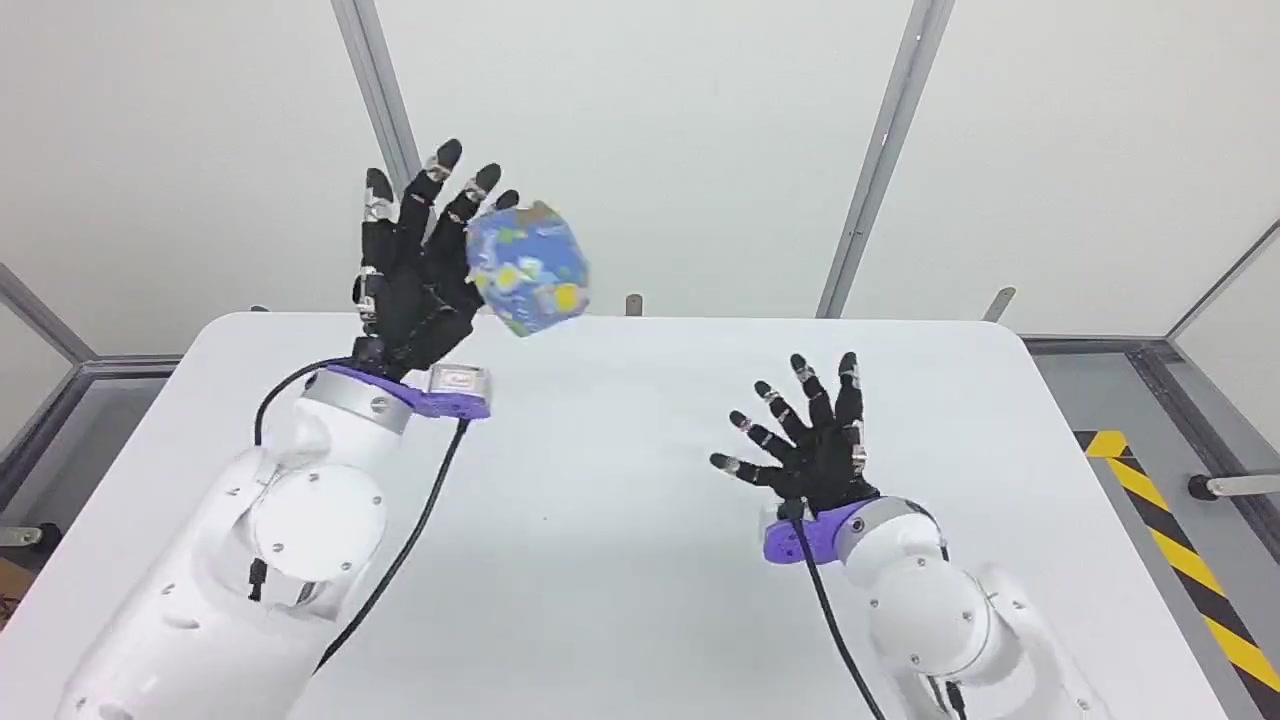} & \throwframe{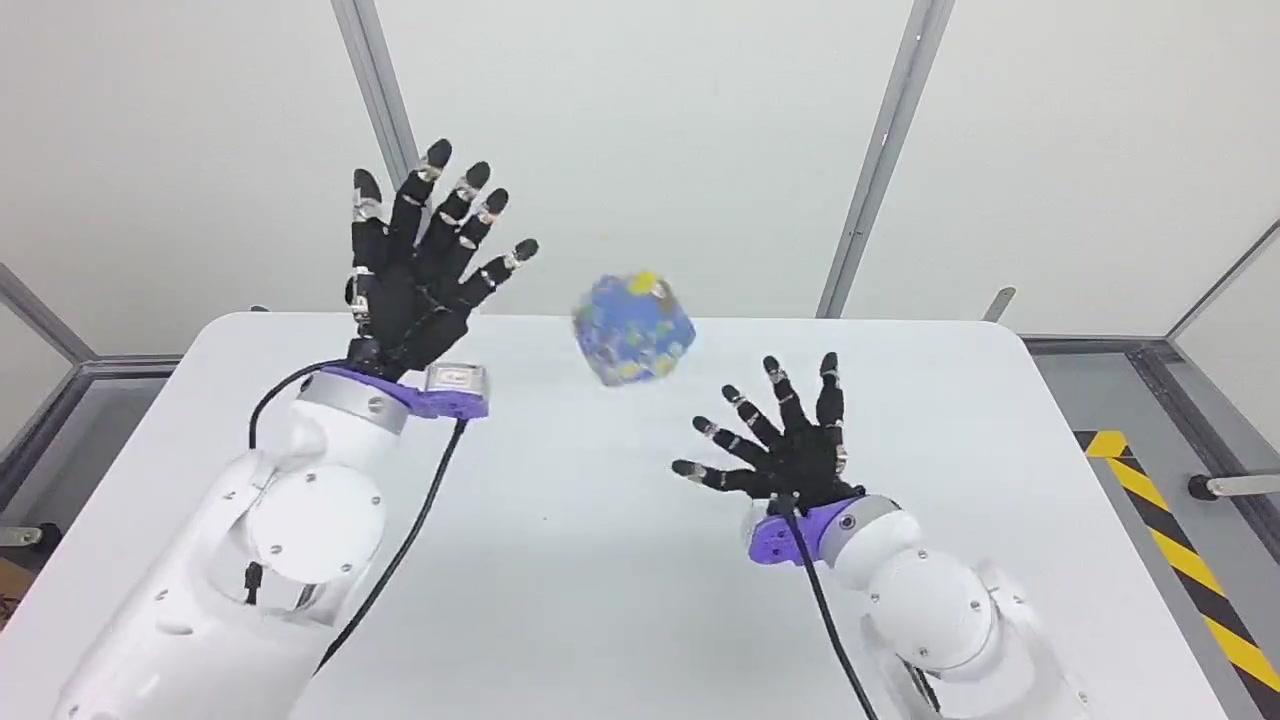} & \throwframe{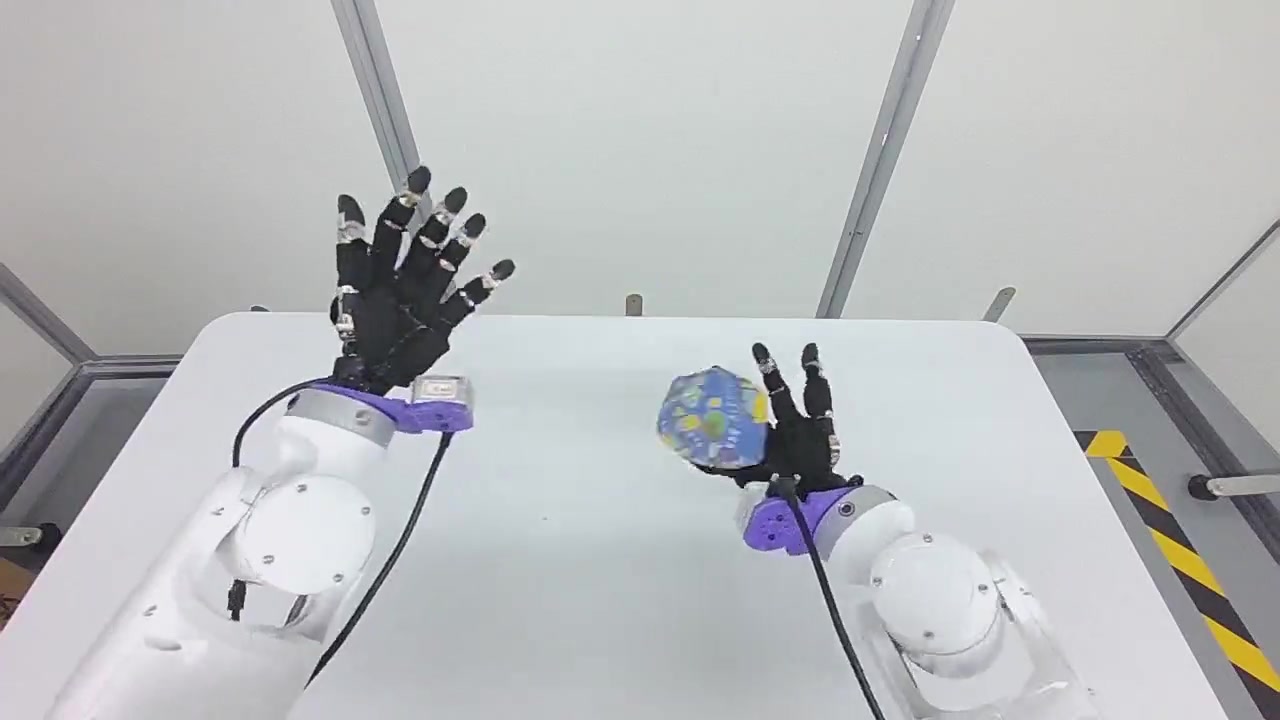} \\
0.0~s \textperiodcentered{} release & 0.1~s \textperiodcentered{} in flight & 0.2~s \textperiodcentered{} caught \\[3pt]
\throwframe{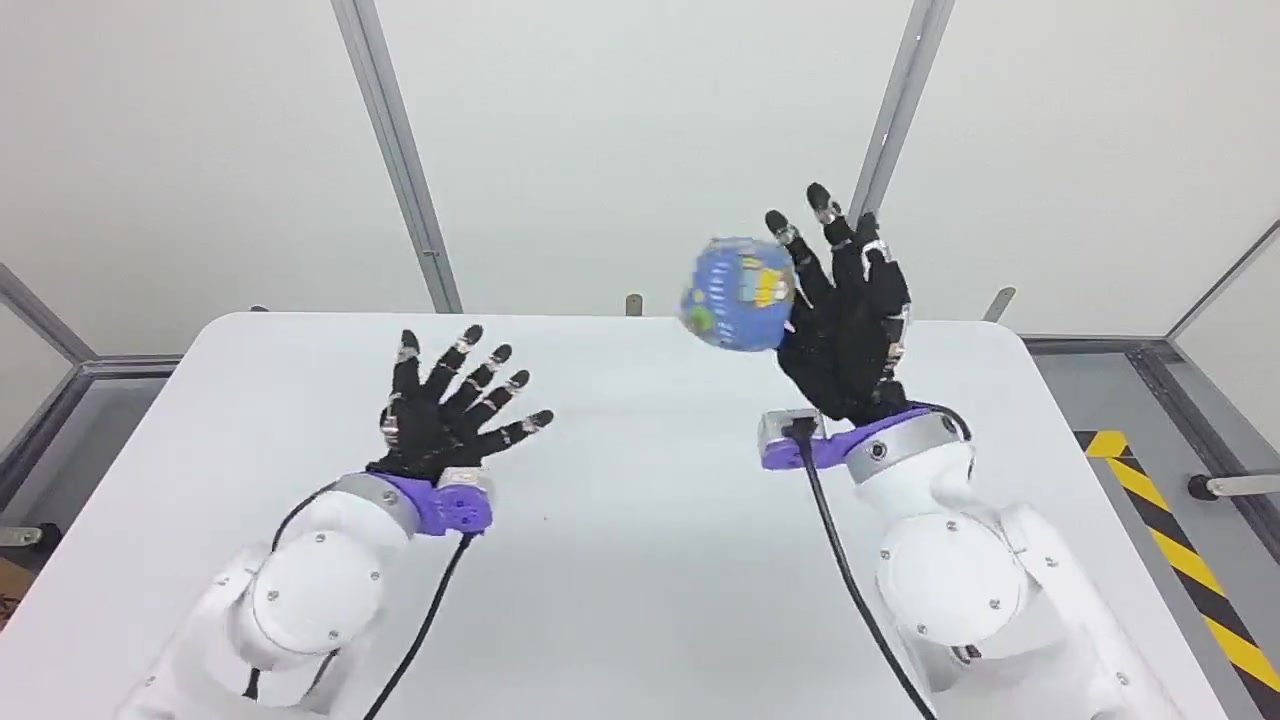} & \throwframe{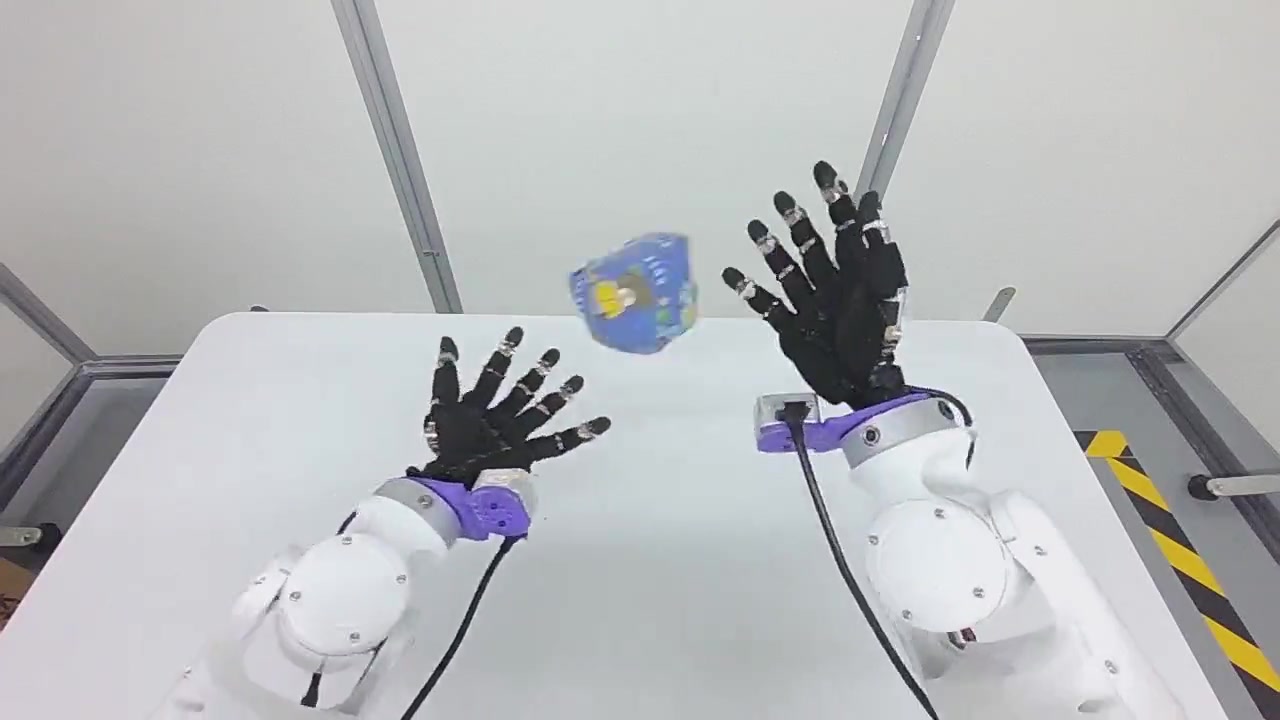} & \throwframe{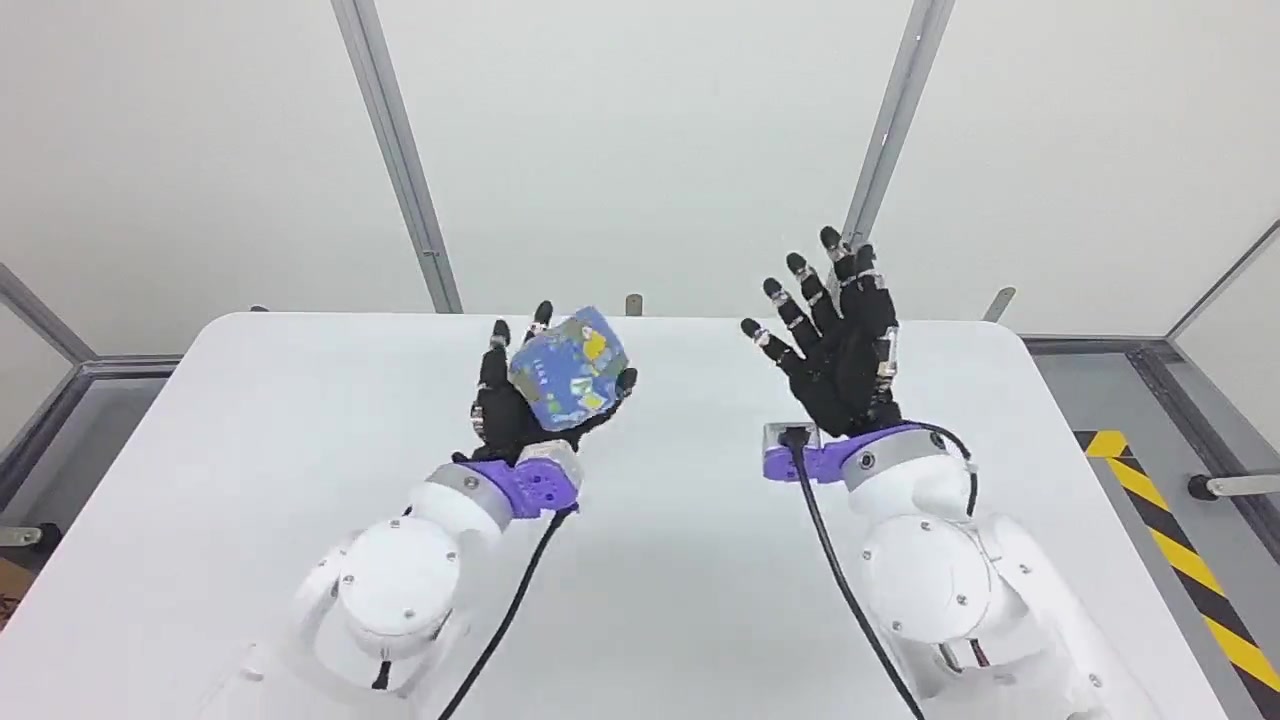} \\
1.1~s \textperiodcentered{} release & 1.2~s \textperiodcentered{} in flight & 1.4~s \textperiodcentered{} caught
\end{tabular}\par
\caption{One round trip with two throws, seen from the head camera. Times are relative to the first release.}\label{fig:frames}
\end{figure}

Dexterous manipulation requires \emph{physical commonsense} --- the reactive, closed-loop intelligence that lets an agent adjust mid-action --- which includes responding quickly, because ``gravity stops for no one''~\cite{zeng2026commonsense}. Consider the sandbag toss: when the robot throws the bag from one hand to the other, the throw itself must be fast enough to give the bag its initial velocity within a fraction of a second, while the receiving hand must react within a fraction of a second. This report describes how we brought a \(\pi_{0.5}\)-based vision--language--action policy~\cite{pi05} to 60~Hz closed-loop control on a bimanual robot with two 7-DoF Tianji Marvin M6-S arms, two WUJI Hand~2 dexterous hands, one head camera, and two wrist cameras (\figref{fig:frames}).

\paragraph{One architecture.} To achieve stable dynamic control, we run all processes on one system clock. Specifically, every sensor reading is time-stamped on this system clock, and fixed schedules drive the rest: the cameras capture at 60~fps, the policy is queried at 60~Hz, and a 120~Hz controller drives the arms and hands. Each inference must finish within one 1/60~s step, so that the policy can re-plan at the camera rate. The robot keeps a stack of time-stamped actions: each plan places its actions on the camera clock, overlapping plans are averaged, and the actions already committed are held fixed when the next plan is computed.

\paragraph{Three challenges.}

\textbf{Challenge 1: end-to-end inference latency.} At 60~Hz, each inference request has a 16.7~ms budget. On an RTX~5090 with three camera views, \(\pi_{0.5}\) takes 44.8~ms per call even with CUDA Graphs and kernel fusion. FlashVLA reduces this to 27.1~ms with three views and 20.3~ms with two~\cite{flashvla}. Physical Intelligence reports 38~ms for the minimal variant of \(\pi_{0.7}\) on different hardware with three camera inputs and five denoising steps~\cite{pi07}. In our three-view benchmark on an RTX~5090, the original JAX implementation had a P50 client round-trip time of 53.48~ms, more than three control periods. Even with an optimized runtime, standard ten-step flow matching took 21.0~ms per request. As described in \secref{sec:inference}, we used HybridFlow~\cite{hybridflow} to generate actions in two steps and ran the model in FlashRT~\cite{flashrt} with an FP8 backbone, a BF16 action expert, custom fused GPU kernels, and CUDA Graph replay. The client decoded and resized the three camera views in parallel, then passed them to the inference server through shared memory. With these optimizations, the on-robot client round-trip time on an RTX~5090 was P50~9.64~ms and P99~9.95~ms.

\textbf{Challenge 2: executing one frame at a time.} Inference runs asynchronously with execution: while the model computes the next plan, the robot keeps executing the current one. Three constraints follow. First, the action chunk from each query must be long enough to cover the model's forward time, so that execution never starves while a plan is in flight; a chunk of 32 steps covers about half a second of motion, ample headroom over the P50 round trip of 9.64~ms and the P99 of 9.95~ms. Second, the observation is asynchronous with the plan it produces. The model is queried with the left-wrist frame, stamped \(T\), even though the P50 delay from that timestamp to request dispatch is about 22~ms, and in the training data each observation is followed directly by its corresponding actions. The system must therefore treat that frame as the current observation and anchor the new plan to it, continuing the motion already underway: by the time the reply arrives, the first actions of its span are already committed. Third, the loop runs stably only if the executed motion matches the plans: the next observation the model receives must stay close to what its own chunks predicted. When the planned trajectory is fast, that takes a controller able to track it closely; otherwise the observations drift and the policy leaves its training distribution. \secref{sec:execution} describes how we schedule actions on the camera clock and use real-time chunking~\cite{rtc,training-rtc} to train the model to generate subsequent actions conditioned on the committed ones. \secref{sec:data} and \secref{sec:mpc-peaks} describe how we keep the executed motion on the plan.

\textbf{Challenge 3: low-latency data and control.} Latency affects the system's capability at two levels. First, the model imitates the latency of data collection: when the arm cannot keep up with the operator, fast skills such as tossing or wrist flips cannot be demonstrated, and the latency that remains between command and motion is recorded in the action labels. At deployment, the same controller in turn introduces its latency into the execution of the model's inference results. \secref{sec:data} rebuilds the path from the operator's hand to the robot's joints: a single-clock, event-driven 120~Hz stack, an arm controller with velocity feedforward and model-based PD gains, and inverse kinematics posed as a constrained quadratic program. On a circular trajectory with a diameter of 150~mm and a period of 4~s, our controller reduces the tracking error from 18.9~mm to 5.3~mm at P50 and from 26.3~mm to 8.5~mm at P99 compared with the arm's default controller. With further gain tuning, the tracking error decreases to 1.6~mm at P50 and 2.2~mm at P99. Measured externally with an IMU pair \cite{rhoyn-teleop-latency}, the end-to-end tracking latency falls from P50~88.2~ms and P99~153.2~ms to P50~25.2~ms and P99~33.7~ms.

\section{End-to-End Inference Latency}\label{sec:inference}

\begin{sectionlead}
When the robot requests its next action plan, the client sends three camera views to the inference server. The end-to-end inference latency is the client round-trip time (RTT): the interval from sending the request to receiving the plan. In the original open-source JAX implementation on a single NVIDIA RTX~5090, the P50 RTT was 53.48~ms. At the 60~Hz planning rate a new request is issued every control period, so the RTT must fit within one 16.7~ms period; the baseline is more than three times that budget. This section describes how we close that gap.
\end{sectionlead}

Unless otherwise noted, the benchmarks in this section use three camera views and our two-step sampler. \secref{sec:hybridflow} directly compares ten-step and two-step sampling. We first optimize model execution on the server, then move image preparation to the client and transfer the inputs through shared memory. Finally, we describe the custom fused operators and single CUDA Graph used in the on-robot deployment.

\subsection{Replay the model computation}
New frames have the same input shapes and follow the same sequence of GPU operations. We moved the model from JAX to the FlashRT inference runtime~\cite{flashrt} so we could capture that sequence once as a CUDA graph and replay it on each request. We kept input preprocessing and action postprocessing the same.

In the WebSocket benchmark with BF16 precision and graph replay, P50 client RTT fell from 53.48~ms to 30.48~ms (model execution from 39.26~ms to 25.74~ms). Quantizing the vision and prefix backbone to calibrated FP8 while keeping the action expert in BF16 (\secref{sec:checks}) brought P50 client RTT down to 17.46~ms and model execution to 12.83~ms---saving 36.02~ms (67.4\%) in client RTT and 26.43~ms (67.3\%) in model execution. In an earlier nine-frame check with fixed noise against the JAX reference, the largest arm-action difference was \(1.88^\circ\) for FP8 and \(0.62^\circ\) for BF16.

\begin{reporttable}{tab:engine-latency}{Execution configurations, P50 model execution time, and P50 client RTT over WebSocket}
\begin{tabularx}{\linewidth}{@{}L{0.26\linewidth}Yrr@{}}
\reporttoprule
\thead{Configuration} & \thead{Execution details} & \thead{Model P50 (ms)} & \thead{Client RTT P50 (ms)}\\
\reportmidrule
JAX baseline & BF16 backbone and action expert. & 39.26 & 53.48\\
FlashRT BF16 & BF16 inference with CUDA Graph replay. & 25.74 & 30.48\\
FlashRT FP8/BF16 & Calibrated FP8 backbone with BF16 action expert. & 12.83 & 17.46\\
\reportbottomrule
\end{tabularx}
\tablenote{Measured on one RTX~5090 with three camera views and two sampling steps; full P50/P99 distributions appear in \tabref{tab:rtt-setups}.}
\end{reporttable}

\subsection{Resize the frame before the request starts}
The cameras deliver more pixels than the \(224\times224\) inputs the model consumes. In the WebSocket benchmark, the client sent 640-pixel-wide frames (\(640\times360\) head and \(640\times362\) wrist views) and waited while the server resized them. Moving resizing to the client reduces the payload and shifts that CPU work ahead of the request.

To isolate the effect of resize location from image transport, we ran a controlled ablation on our earlier FP8 serving pipeline (\tabref{tab:transport}). Keeping WebSocket while moving resizing to the client lowered P50 RTT from 20.2--20.8~ms to 16.5--17.0~ms. With the same client-side resizing, switching to shared memory on a single host brought the P50 down to 15.7--16.3~ms. On the updated FP8/BF16 benchmark in \tabref{tab:rtt-setups}, sending model-sized images over shared memory similarly lowers P50 client RTT from 17.46~ms to 13.57~ms (a 3.89~ms saving).

\begin{reporttable}{tab:transport}{Client RTT and action outputs by resize location and transport (earlier FP8 ablation)}
\begin{tabularx}{\linewidth}{@{}lYrrl@{}}
\reporttoprule
\thead{Resize location} & \thead{Image transport} & \thead{P50 RTT (ms)} & \thead{P99 RTT (ms)} & \thead{Actions vs.\ baseline}\\
\reportmidrule
Server & WebSocket & 20.2--20.8 & 21.2--21.6 & Baseline\\
Client & WebSocket & 16.5--17.0 & 17.2--17.8 & Exact match\\
Client & Shared memory & 15.7--16.3 & 16.4--17.2 & Exact match\\
\reportbottomrule
\end{tabularx}
\tablenote{P50 is the median RTT, and P99 is the 99th percentile. The ranges show how each percentile varied across benchmark runs on the earlier FP8 pipeline. An exact match means the action output matched the baseline on the tested inputs.}
\end{reporttable}

\subsection*{What the client clock measures}
Across the image-transport tests we saved about 4--5~ms of P50 RTT. Resizing on arrival moves the CPU work ahead of the request, as \figref{fig:timing} shows. When both processes run on the same host, the client passes the resized image through shared memory instead of sending the payload over WebSocket. In the deployed Rust client (\secref{sec:benchmark-to-robot}), parallel JPEG decoding, resizing, and copying inputs into shared memory all complete before the RTT timer starts.

\par\medskip\noindent\begin{minipage}{\linewidth}
\centering
\begin{tikzpicture}[x=1mm,y=1mm,
  stage/.style={draw=rulestrong,fill=panel,line width=0.55pt,
    minimum width=32mm,minimum height=12mm,inner sep=0pt,align=center,
    font=\latosemibold\fontsize{8.7}{11}\selectfont,text=ink},
  annotation/.style={font=\latomedium\fontsize{8.2}{10}\selectfont,text=accenttext,
    inner sep=1pt},
  timebrace/.style={decorate,decoration={brace,amplitude=2.5pt},draw=accent,line width=0.7pt}]
  \foreach \x/\id/\titletext/\detail in {
      16.3/resize/Resize on client/On image arrival,
      55.4/send/Send request/Model-sized image,
      94.5/gpu/Run inference/GPU executes model,
      133.6/receive/Receive action/Back at the client}{
    \node[stage] (\id) at (\x,0) {\strut\titletext\\
      {\sffamily\mdseries\fontsize{8.2}{10.5}\selectfont\color{inktwo}\strut\detail}};
  }
  \foreach \from/\to in {resize/send,send/gpu,gpu/receive}
    \draw[inkthree,line width=0.65pt,-{Stealth[length=1.6mm]},shorten >=1.2pt,shorten <=1.2pt]
      (\from.east) -- (\to.west);
  \draw[timebrace] ([yshift=2pt]gpu.north west) -- ([yshift=2pt]gpu.north east)
    node[midway,above=3.8pt,annotation]{GPU compute time};
  \draw[timebrace] ([yshift=-2pt]receive.south east) -- ([yshift=-2pt]send.south west)
    node[midway,below=3.8pt,annotation]{Client round-trip time (RTT)};
\end{tikzpicture}\par
\captionsetup{hypcap=false}

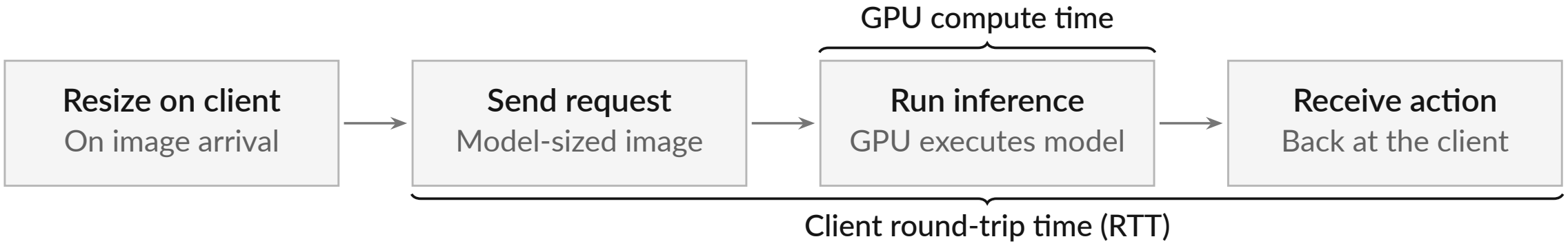
\captionof{figure}{Client RTT begins when the client sends the request. With resizing on arrival, the CPU finishes resizing before this interval. GPU compute time covers model execution on the device.}\label{fig:timing}
\end{minipage}\par

\subsection{Two-step action generation with HybridFlow}\label{sec:hybridflow}\label{sec:p3-hybridflow}

A flow-matching action expert usually integrates its velocity field in about ten small steps.
On the RTX~5090 at our deployed FP8/BF16 precision (before the custom operator optimizations of \secref{sec:operator-opt}), ten integration steps take 20.28~ms of P50 model execution time per inference, longer than one 16.7~ms control step at 60~Hz.

We use HybridFlow~\cite{hybridflow}, a two-step generation method that combines flow matching with MeanFlow~\cite{meanflow}.
Each inference produces an action chunk of 32 time steps, starting at the observation time, for all 54 joints.
Arm actions are expressed relative to the measured arm pose; hand actions are absolute joint positions.

On the same GPU, runtime, and precision, HybridFlow takes 12.72~ms of P50 model time---37.3\% less---and in a 200-request timing run every request completed within one camera frame (P50 RTT 13.57~ms vs.\ 20.99~ms for ten steps; \tabref{tab:rtt-setups}); in offline evaluation, its action accuracy was nearly the same as with ten steps.

\Needspace{7\baselineskip}
\subsection{Check the action outputs}\label{sec:checks}
We used real robot observations to check how moving image processing and changing numerical precision affected the actions returned to the client.

\textbf{Move resizing to the client.} We applied the same resize operation on the client that we had used on the server. On the observations we tested, both client-side configurations---WebSocket and shared memory---returned actions that matched the original pipeline exactly.

\textbf{Keep the action expert in BF16.} In offline tests on a throwing task, the full FP8 model raised the action error by only about 1.6\% relative to BF16, but its planned arm and hand motion was about 71\% rougher. In the deployed policy (\secref{sec:operator-opt}), the action expert therefore stays in BF16; in an earlier bench comparison, this added about 0.3~ms to the P50 end-to-end time.

\textbf{Repeat the same request.} With the input and configuration held fixed, repeated runs produced bitwise-identical actions.

\subsection{Operator optimizations in the deployed policy}\label{sec:operator-opt}

With two-step sampling and shared-memory transport, the baseline FlashRT runtime still spent 12.72~ms in model execution (\tabref{tab:rtt-setups}). To increase headroom within the 16.7~ms control budget without giving up the BF16 action expert or committed-action conditioning (\secref{sec:execution}), we wrote custom fused operators across all three stages of the deployed policy. Together, these operators lower P50 model execution time to 9.67~ms under segmented replay and 9.48~ms under single-graph replay---a 25.5\% reduction under single-graph replay over the baseline FlashRT execution.

\paragraph{Vision encoder.}
The SigLIP encoder processes the three camera views on separate branches
of the CUDA graph. Its FP8 matrix multiplications use calibrated weights
and static activation scales. Depending on the projection, we fuse bias
addition, GELU activation, activation quantization, or residual addition
into the matrix-multiplication epilogue. The kernel writes its output in
the format consumed by the next operation, eliminating the need to write
intermediate results to device memory. Visual attention uses FP16
accumulation.

\paragraph{Language model (prefix encoder).}
The language model encodes the visual and text tokens to produce the
prefix keys and values used by the action decoder. We pack the QKV,
attention-output, and feed-forward projection weights in the layouts
required by their kernels and fix the selected matrix-multiplication
algorithms at build time. In layers~0--16, we fuse QKV projection with
rotary position encoding and compute attention over valid tokens.
Before the next projection, a single kernel performs residual addition,
RMS normalization, and FP8 conversion. Layer~17 ends once it has
produced the prefix keys and values needed by the decoder.

\paragraph{Action decoder.}
The BF16 HybridFlow decoder reuses the prefix keys and values across
both sampling steps. At each step, it writes the action keys and values
directly after the valid prefix in the cache. A split-KV attention
kernel partitions the valid key/value sequence and combines the partial
results. To reduce intermediate reads and writes, we fuse adaptive RMS
normalization with step-specific modulation and fuse gating with the
residual update. To support real-time chunking (\secref{sec:execution}),
we capture one CUDA graph per committed-action prefix length
(\(d=0,\ldots,6\)).

\subsection{From benchmark to robot}\label{sec:benchmark-to-robot}

\tabref{tab:rtt-setups} reports model execution time and client
round-trip time (RTT) on a single RTX~5090 with three camera inputs.
In the WebSocket benchmarks, JAX and FlashRT used the same inputs and
two-step sampler. With a BF16 backbone and a BF16 action expert, P50
model execution time was 39.26~ms in JAX and 25.74~ms in FlashRT.
With an FP8 backbone and a BF16 action expert, FlashRT took P50 12.83~ms, and the P50 client RTT was 17.46~ms.

We compared ten-step flow matching with two-step HybridFlow using the
same FlashRT runtime, FP8 backbone, BF16 action expert, and inputs.
Across 200 requests per configuration, all ten-step requests exceeded
the 16.67~ms control period, while all two-step requests returned
within it.

\begin{reporttable}{tab:rtt-setups}{Model execution time and client
round-trip time on the RTX~5090. Each latency entry gives the median
(P50) and the 99th percentile (P99) in milliseconds.}
\fontsize{8.5}{11.4}\selectfont
\setlength{\tabcolsep}{3pt}
\begin{tabular*}{\linewidth}{@{\extracolsep{\fill}}llcrr@{}}
\reporttoprule
\thead{Configuration} &
\thead{Backbone / expert} &
\thead{Steps} &
\thead{Model P50 / P99} &
\thead{RTT P50 / P99} \\
\reportmidrule
\multicolumn{5}{@{}l}{{\latosemibold\color{inkthree}Runtime and transport benchmarks}} \\[1pt]
JAX, WebSocket
  & BF16 / BF16 & 2 & 39.26 / 39.56 & 53.48 / 57.26 \\
FlashRT, WebSocket
  & BF16 / BF16 & 2 & 25.74 / 25.78 & 30.48 / 31.26 \\
FlashRT, WebSocket
  & FP8 / BF16 & 2 & 12.83 / 12.88 & 17.46 / 18.21 \\
FlashRT, model-sized images via SHM\textsuperscript{\dag}
  & FP8 / BF16 & 2 & 12.72 / 12.77 & 13.57 / 13.87 \\
\reportmidrule
\multicolumn{5}{@{}l}{{\latosemibold\color{inkthree}Sampling-step comparison}} \\[1pt]
Ten-step flow matching
  & FP8 / BF16 & 10 & 20.28 / 20.29 & 20.99 / 21.19 \\
Two-step HybridFlow\textsuperscript{\dag}
  & FP8 / BF16 & 2 & 12.72 / 12.77 & 13.57 / 13.87 \\
\reportmidrule
\multicolumn{5}{@{}l}{{\latosemibold\color{inkthree}On-robot deployment}} \\[1pt]
Python/FlashRT, custom kernels, SHM
  & FP8 / BF16 & 2 & 9.67 / 9.78 & 11.43 / 13.06 \\
Rust, full-graph replay, SHM
  & FP8 / BF16 & 2 & 9.48 / 9.59 & {\latosemibold 9.64 / 9.95} \\
\reportbottomrule
\end{tabular*}
\tablenote{SHM denotes same-host shared memory. In the WebSocket
benchmarks, the client sends one \(640 \times 360\) head-camera image
and two \(640 \times 362\) wrist-camera images (width by height, in
pixels); the server resizes each image to \(224 \times 224\) pixels.
\textsuperscript{\dag}These two rows report measurements from the same
200-request run.}
\end{reporttable}

The final two rows report independent on-robot runs of the same sandbag throw-and-catch policy. Both deployments resize images on the client and pass them to the server through shared memory. The Python/FlashRT deployment replays the vision encoder, prefix encoder, and action decoder as separate CUDA graph segments. The Rust deployment replays all three stages in a single CUDA graph. P50 model execution time was 9.67~ms in the Python/FlashRT run and 9.48~ms in the Rust run.

The two clients use different timing boundaries for round-trip time (RTT). The Python client starts its timer before copying the inputs into shared memory. The Rust client starts its timer after the input copy and stops it after copying out the returned actions. In the Rust run, P50 server processing time was 9.49~ms, and P50 client RTT was 9.64~ms. During active policy control, 43,010 of 43,011 completed requests had a client RTT within one 60~Hz control period.

\secref{sec:deployed-latency} reports latency from the input image timestamps to publication of the first command from each plan in the timed Rust deployment. The P50 was 35.35~ms from the left-wrist image timestamp and 41.69~ms from the oldest of the three input timestamps.

\subsection*{Key numbers}
\begin{metricgrid}{3}
\resultcard{Runtime and precision}{67.4\%}{Reduction in P50 client RTT}
  {JAX BF16 to FlashRT FP8/BF16\newline 53.48 to 17.46~ms}
\resultcard{Benchmark (WebSocket)}{13.57~ms}{P50 RTT with two-step HybridFlow}
  {Ten-step flow matching: P50 20.99~ms}
\resultcard{On-robot deployment}{9.64~ms}{P50 client RTT}
  {P99: 9.95~ms}
\end{metricgrid}

All three numbers refer to client RTT on one RTX~5090.

\section{Executing One Frame at a Time}\label{sec:execution}

For this task we add two things: training that conditions on actions the robot has already committed to, and a streaming execution loop running at 60~Hz.

\subsection{Put every action on the camera clock}

Each inference request is time-stamped with the timestamp \(T\) of the left-wrist camera image.
For the other cameras and the robot's joint readings, the Rust client selects the available samples whose timestamps are nearest to \(T\).
The \(j\)-th action in the returned chunk is scheduled for time \(T + j/60\)~s.
The execution loop works as follows:

\begin{itemize}
\item \textbf{Request.} At each 60~Hz action step, if no request is outstanding, the client sends the latest available observation together with the committed actions, and keeps executing the current plan while it waits.
\item \textbf{Accept.} Each action holds a 16.7~ms slot that starts at its scheduled time. When the reply arrives, actions whose slots have already ended are discarded; the schedule is never stretched. In the timed Rust deployment (43,011 requests; \secref{sec:deployed-latency}), replies arrive P50 32.01~ms after \(T\)---within the slot of step~1 (16.7--33.3~ms) in 58.0\% of requests and step~2 (33.3--50.0~ms) in 42.0\%. Paired with the first published command (43,009 plans), the new plan first contributes in step~1 for 38.1\% of plans and in step~2 for 61.9\% (P50 35.35~ms after \(T\)); the remaining plans, fewer than 0.1\%, fall in step~3.
\item \textbf{Average.} At each control step, the overlapping recent plans are averaged.
\item \textbf{Low-level control.} A 120~Hz controller interpolates and rate-limits the commands sent to the motors.
\end{itemize}

All three cameras capture at 60~fps. The client schedules actions at 60~Hz, a 120~Hz controller interpolates them, and the arms' onboard controllers run at 1~kHz.
On the robot, the policy returns about 60 new plans per second.
Averaging recent plans keeps the motion smooth.

\begin{figure}[!htb]
\centering
\includegraphics[width=\linewidth]{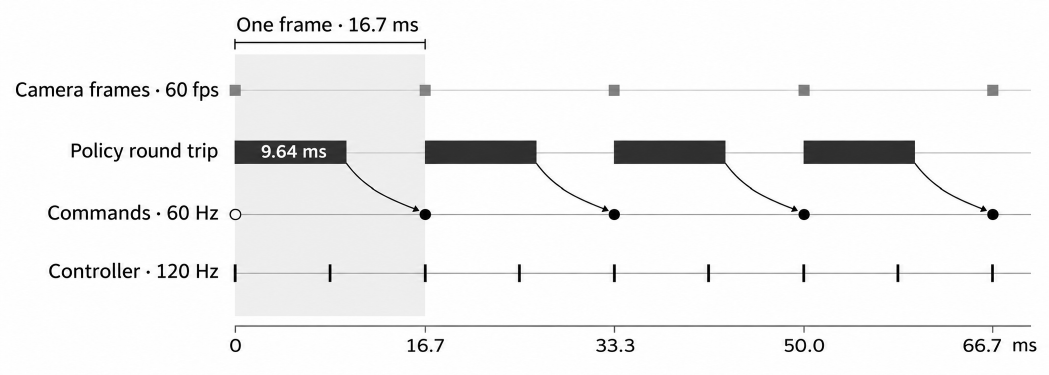}
\caption{One control cycle, drawn to scale. In the timed Rust deployment, the P50 round trip of 9.64~ms and the P99 of 9.95~ms both fit well within one 16.7~ms camera frame; 43,010 of 43,011 completed requests (99.998\%) returned within 16.7~ms. A 120~Hz controller interpolates the 60~Hz commands for the motors. The diagram idealizes request timing by starting each request at frame arrival; on the robot, the left-wrist frame is selected, decoded, and copied into shared memory before the request leaves at P50 \(T + 22.37\)~ms.}\label{fig:cycle}
\end{figure}

\subsection{Train the model to respect committed actions}

By the time a new chunk arrives, the robot has already executed or scheduled its first one or two actions (in the timed Rust run, 39.1\% of requests committed one action, 60.9\% committed two, and only two of 43,011 requests committed three).
We call these the \emph{committed actions}.
Following real-time chunking~\cite{rtc,training-rtc}, we condition the model on these committed actions during training, so that each new chunk continues from them.
At inference:

\begin{itemize}
\item \textbf{Hold them fixed.} The committed actions stay fixed throughout sampling, so only the remaining actions are generated.
\item \textbf{Check consistency.} The server returns the committed actions unchanged, and the robot-side client compares them with what it sent and flags any mismatch.
\end{itemize}

\begin{figure}[!htb]
\centering
\includegraphics[width=\linewidth]{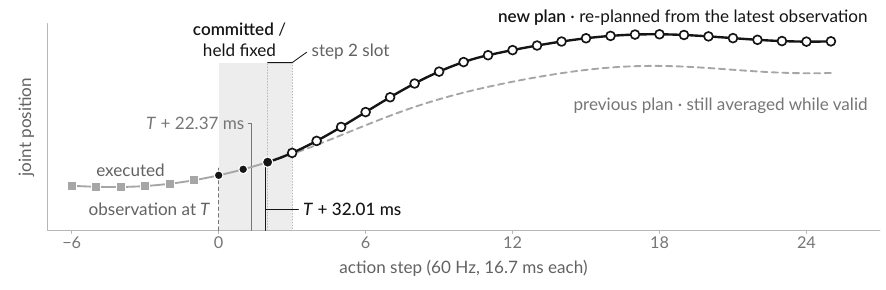}
\caption{A handoff between two consecutive plans, drawn with P50 timing from the timed Rust deployment (shown for the majority two-step committed prefix, \(d=2\)). Steps 0 and 1 are committed and held fixed. The request leaves 22.37~ms after the left-wrist image timestamp~\(T\) and the reply arrives at 32.01~ms---ahead of the step~2 boundary at 33.3~ms---so the new plan is ready to contribute at step~2 (first command published at P50 35.35~ms after~\(T\)). When only one step is committed (\(d=1\), 39.1\% of requests), the new plan can contribute starting at step~1.}\label{fig:handoff}
\end{figure}

\subsection{When inference misses a step}

The client issues commands at 60~Hz, with at most one inference
request in flight. If the reply has not arrived by the next
control tick, the client issues the action scheduled for that
tick from the current plan and lets the request finish.
When the reply arrives, the scheduler discards actions whose
slots have ended. The remaining actions keep their original
timing on the camera clock.

\begin{figure}[H]
  \centering
  \includegraphics[width=\linewidth]{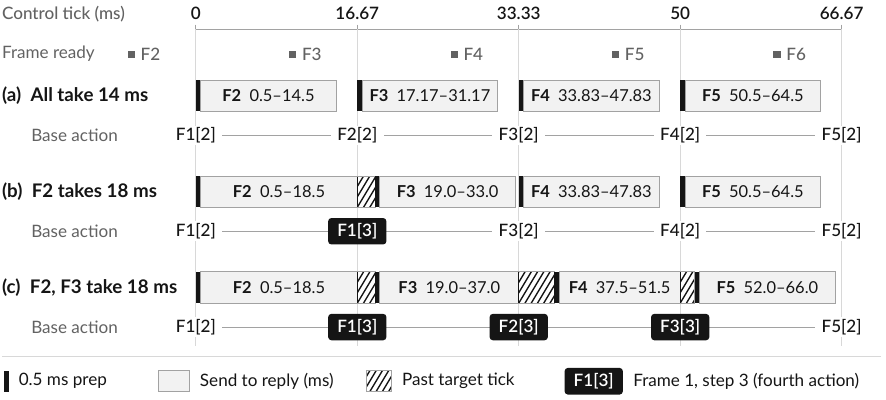}
  \caption{Illustrative inference schedules at 60~Hz.
  We use round-trip times of 14~ms and 18~ms to show how
  a late reply can affect subsequent control ticks.
  The examples assume that each frame is available 10~ms
  after capture and that preparing a request takes 0.5~ms.
  The camera captures F3 at 0~ms.
  Each tick shows the action from the newest available plan
  before averaging.
  Hatched regions mark the time beyond the target tick.
  In the timed Rust deployment, the median client RTT
  was 9.64~ms.}
  \label{fig:missed-step}
\end{figure}

After a missed tick, the client can start the next request
with the latest available frame as soon as the previous reply
arrives, without waiting for another tick.
\mbox{\hyperref[fig:missed-step]{Figure~\ref*{fig:missed-step}}}
illustrates how the client can catch up.
In \mbox{\hyperref[fig:missed-step]{Figure~\ref*{fig:missed-step}b}},
the reply for F2 arrives at 18.5~ms.
The client sends the request for F3 at 19~ms and receives
its plan at 33~ms, in time for the 33.33~ms tick.

A request can miss a tick even when its round trip takes
less than one control period.
In \mbox{\hyperref[fig:missed-step]{Figure~\ref*{fig:missed-step}c}},
two late replies delay the request for F4 until 37.5~ms,
leaving only 12.5~ms before the 50~ms tick.
The request takes 14~ms, so the client uses F3[3] at 50~ms.
By the next tick at 66.67~ms, F5 is already available.

In the timed Rust deployment, only one of 43,011 completed
requests had a client RTT above 16.7~ms, and fewer than
0.05\% of replies arrived after the next control tick.

\section{Low-Latency Data and Control}\label{sec:data}

\begin{metricgrid}{3}
\keynum{Tracking latency}{25.2~ms}{P50 end-to-end\newline tracking latency}{P99 33.7~ms}
\keynum{Tracking error}{5.3~mm}{P50 on a circular path\newline
150~mm diameter, 4~s period}{P99 8.5~mm}
\keynum{Transport latency}{0.31~ms}{P50 from command publication\newline to arm-controller write}{P99 0.65~ms}
\end{metricgrid}

Between the operator's hand and the robot's joints sit tracking, inverse kinematics, message transport, a joint controller and the motors. Each stage adds latency and tracking error, and together they open a gap between the motion that is commanded and the motion the robot makes. During data collection, an operator who has to wait for the arm cannot demonstrate fast skills, and the latency that remains is recorded in every action label. At deployment, the policy's commands pass through the same arm controller, and its latency adds to the model's.

We use \emph{latency} for any delay along this chain and we report two of them. \emph{End-to-end tracking latency} is the delay with which the robot reproduces a motion of the operator's hand; we measure it with two IMUs on one clock, one worn on the hand and one mounted on the robot's flange, so that it includes every stage of the chain and depends on no host timestamp. \emph{Transport latency} is the delay between publishing a command and writing it to the arm controller, which isolates the software. \emph{Tracking error} is the distance between the commanded and the measured end-effector position at the same instant. Throughout this section, \emph{default} refers to the arm's default controller: the vendor's inverse kinematics driving the arm controller in its default joint-impedance mode, on the same host and pipeline.

We measure these quantities and remove them where they arise. The whole chain runs on one host and one clock as an event-driven 120~Hz pipeline. The arm controller runs with velocity feedforward and with PD gains chosen on an identified model. Inverse kinematics is solved as one small quadratic program per arm, with smoothness and safety written as constraints instead of filters. Two independent methods verify the result: internal timestamping along the chain, and an external IMU pair that does not depend on any host timestamp.

\subsection{System setup}

\begin{figure}[!ht]
\centering
\includegraphics[width=0.6\linewidth]{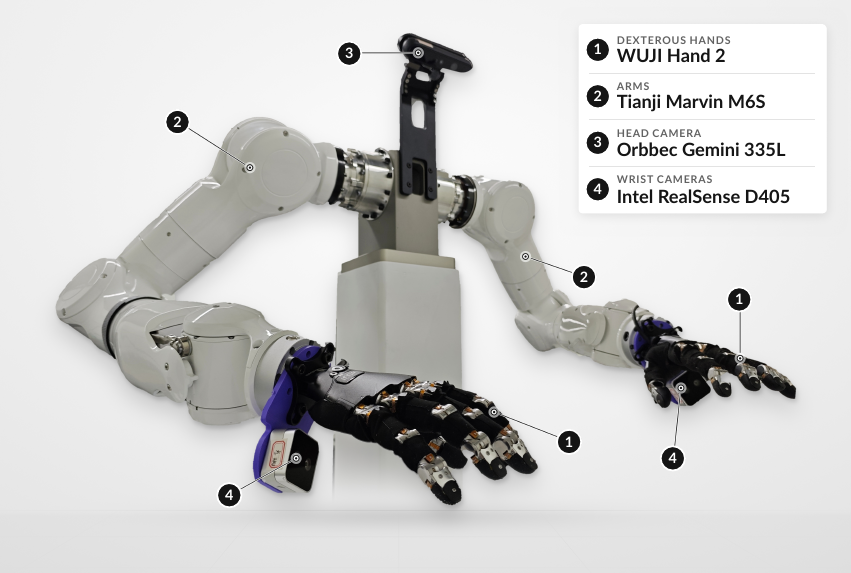}
\caption{The robot platform: two 7-DoF Tianji Marvin M6S arms with WUJI Hand~2, an Orbbec Gemini 335L head camera, and an Intel RealSense D405 camera on each wrist.}
\label{fig:setup}
\end{figure}

The robot is a bimanual station (\figref{fig:setup}): two 7-DoF arms, each carrying a WUJI Hand~2, with one head camera and a camera on each wrist. The operator wears five trackers and two gloves, and no headset. The wrist trackers give the absolute 6-D pose of each hand, which becomes the flange target. The upper-arm trackers resolve the arm's redundant degree of freedom, so the robot's elbow sits on the same side as the operator's. The gloves capture finger motion separately. \tabref{tab:platform} lists the components.

\begin{table}[H]
\centering\tablefont
\caption{Platform components.}
\label{tab:platform}
\begin{tabularx}{\linewidth}{@{}L{26mm}Y@{}}
\reporttoprule
\thead{Subsystem} & \thead{Configuration} \\
\reportmidrule

Hands & 2 × WUJI Hand 2, 20 active DoF each; 1~kHz state \\

Arms & 2 × 7-DoF Tianji Marvin M6S, joint impedance control with torque sensing; 500~Hz state \\

Cameras & Head Orbbec Gemini 335L (720p, 60~fps); 2 × wrist Intel RealSense D405 (848 × 480, 60~fps) \\

Operator kit & 5 × HTC Vive Tracker (chest, wrists, upper arms), no headset; 2 × WUJI Glove with electromagnetic finger tracking \\

Host & One x86 industrial PC; ROS 2 Humble in three containers on one clock; one NVIDIA RTX 5090 for policy inference \\

\reportbottomrule
\end{tabularx}
\end{table}

The software is split into three roles on one host---robot, teleop and recorder---and they share one system clock. Messages stay on the loopback interface and carry timestamps from that clock, so any two of them subtract directly; commands and states are best effort with a queue depth of one, so a slow reader gets the newest value rather than a backlog; and the robot accepts timestamped joint commands from an operator or from a policy through the same interface. For everything measured below, that is all that has to hold.

\subsection{Measuring the latency and splitting the total}
\label{sec:measure}

We measure end-to-end tracking latency using two IMUs synchronized on a shared microcontroller clock, following the method of~\cite{rhoyn-teleop-latency}. One IMU is mounted on the operator's hand and the other on the robot's flange. This measurement captures the entire path from human motion to physical robot response, including motion capture, inverse kinematics, communication, and actuator dynamics.

\begin{figure}[H]
\centering
\includegraphics[width=\linewidth]{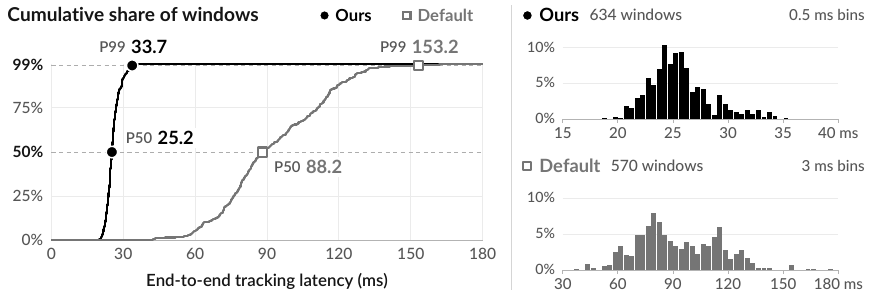}
\caption{End-to-end tracking latency distributions for the default controller and ours. The left panel shows the cumulative distributions, with P50 and P99 marked explicitly. The right panels show the corresponding latency histograms, using 0.5~ms bins for our controller and 3~ms bins for the default controller.}
\label{fig:fig5_imu_takes_short}
\end{figure}

We recorded three 60~s trials per controller on the same robotic arm, keeping both IMUs in place. As shown in \figref{fig:fig5_imu_takes_short}, our controller reduces end-to-end tracking latency from 88.2 to 25.2~ms at P50 and from 153.2 to 33.7~ms at P99, corresponding to reductions of 71.4\% and 78.0\%, respectively. The narrower latency distribution also indicates more consistent tracking performance.

\begin{figure}[!htb]
\centering
\includegraphics[width=0.98\linewidth]{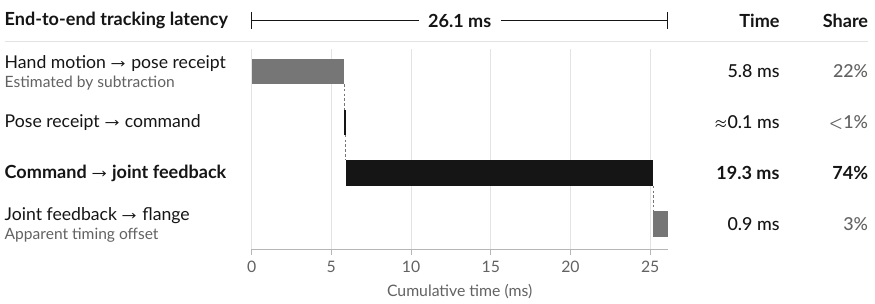}
\caption{End-to-end tracking latency in one 60~s trial. Each bar starts where the preceding interval ends. Black bars show intervals measured on the host clock. Gray bars show the estimated delay before pose receipt and the apparent timing offset at the flange.}
\label{fig:latency_split}
\end{figure}

In one 60~s trial with our controller, the interval from command publication to joint feedback accounted for 19.3~ms, or 74\% of the 26.1~ms end-to-end tracking latency (\figref{fig:latency_split}). We estimated the total from the full IMU traces for this trial. The percentiles in \figref{fig:fig5_imu_takes_short} summarize 2~s windows pooled across three trials per controller.

\textbf{Tracking and measurement uncertainty.}
The apparent 0.9~ms delay between joint feedback and flange motion is consistent with timing uncertainty from IMU clock alignment and filtering. Subtracting this offset and the two host-measured intervals from the total leaves an estimated 5.8~ms from hand motion to pose receipt. This estimate includes sensor fusion, wireless transmission, and sampling. At 120~Hz, the expected wait for the next sample is 4.2~ms if motion onset is uniformly distributed within a sampling period.

\textbf{Pose processing.}
The teleoperation node retargets the hand, solves one quadratic program per arm, and publishes the commands. This stage took approximately 0.1~ms per tick, with a P99 of 1.0~ms. In a separate offline replay, the inverse kinematics solver alone took 0.030~ms at P50 and 0.041~ms at P99 per arm per tick (\secref{sec:software}).

\textbf{Command delivery and servo response.}
The 19.3~ms interval includes both command delivery and the arm's response. Measured from publication to the controller write, delivery over direct Ethernet took 0.31~ms at P50 and 0.65~ms at P99. The controller reports joint positions at 500~Hz, corresponding to a sampling interval of 2~ms and an average sampling delay of 1~ms under a uniform sampling-phase assumption. The short delivery time points to the position control loop and motor response as the main targets for reducing end-to-end tracking latency (\secref{sec:servo}).

\subsection{The servo loop}
\label{sec:servo}

As shown in \figref{fig:latency_split}, the interval from command publication to joint feedback accounts for approximately 74\% of the end-to-end tracking latency. In the default joint-impedance mode, the position-feedback term generates corrective torque in proportion to the joint position error. During continuous motion, reliance on position feedback can result in a persistent tracking lag. Recent work on humanoid teleoperation identifies position-only control as a fundamental source of tracking latency and demonstrates the effectiveness of velocity feedforward in reducing it~\cite{xiong2026extremcontrol}.

We operate the arm controller in PD mode with velocity feedforward. Following the principled gain selection method of~\cite{xiong2026extremcontrol}, we tune the proportional and derivative gains using an identified dynamic model of the arm. This configuration improves tracking responsiveness while maintaining compliance and limiting the amplification of the operator's hand tremor.

To evaluate tracking accuracy, we commanded the arm to trace a circular trajectory with a diameter of 150~mm and a period of 4~s (0.25~Hz). After discarding the first lap, we interpolated the measured end-effector position at each of the 2,400 remaining command timestamps and computed the three-dimensional Euclidean distance between the commanded and measured positions.

\begin{figure}[H]
\centering
\includegraphics[width=\linewidth]{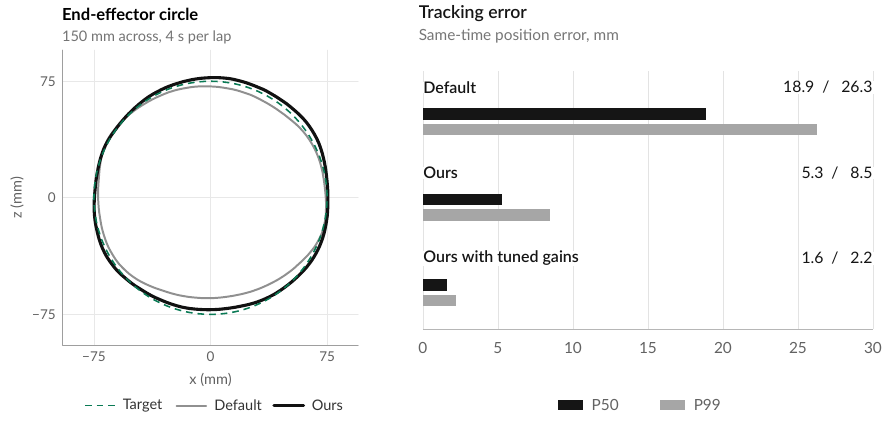}
\caption{End-effector tracking accuracy on a circular trajectory with a diameter of 150~mm and a period of 4~s (0.25~Hz). The left panel shows the commanded and measured trajectories projected onto the motion plane. The right panel compares the P50 and P99 of the 3D position error across the three controller configurations. All errors are computed without temporal alignment to preserve the contribution of tracking latency.}
\label{fig:tracking}
\end{figure}

As shown in \figref{fig:tracking}, our controller reduces the P50 / P99 tracking error from 18.9 / 26.3~mm with the default controller to 5.3 / 8.5~mm. With further gain tuning, the tracking error decreases to 1.6 / 2.2~mm at P50 and P99, respectively.

\subsection{Keeping the software off the critical path}\label{sec:software}

\paragraph{An event-driven pipeline.}
Every stage of the chain is triggered by the arrival of its input rather than by its own timer. Each tracker sample triggers one IK solve and one command, and the command is written to the arm controller inside the callback that receives it. One 120~Hz tick therefore flows from tracker to joint command without resampling, which removes up to one 8.33~ms polling period per stage. It also evens out the command intervals: the controller had been reading uneven intervals as velocity noise, and the smoothing filter that masked this noise could be removed. The state stream holds a steady 500~Hz, and a command is written P50 0.31~ms after it is published.

\paragraph{Inverse kinematics as a constrained QP.}
Filters and rate limiters placed after an IK solver each add latency. We build smoothness and safety into the solver instead, as constraints. The IK uses a screw-theoretic (product-of-exponentials) model of the arm \cite{lynch2017modern} and poses differential IK as a constrained quadratic program \cite{tedrake2024manipulation}. At each tick it solves one 7-variable QP per arm with ProxQP \cite{bambade2022proxqp} and integrates the result.

\begin{equation}
\begin{tabular}{@{}l@{\quad}l@{\qquad}l@{}}
\(\displaystyle\min_{v\in\mathbb{R}^7}\)
  & \multicolumn{2}{@{}l@{}}{\(\displaystyle
    \lVert J_b(q)\,v-V^*\rVert_W^2
    +w_\psi\,\frac{(J_\psi v-\dot\psi^*)^2}{\lVert J_\psi\rVert^2}
    +w_\beta(\sigma)\,(v_4-\dot\beta^*)^2
    +\lambda(\sigma)^2\lVert v\rVert^2
\)}\\[7pt]
s.t. & \(|v_j|\le\min\bigl(v_{\max},\,|v_j^-|+a_j\Delta t\bigr)\)
  & \constraintlabel{velocity and acceleration}\\
& \(|v_j-v_j^-|\le 2a_j\Delta t\)
  & \constraintlabel{braking}\\
& \(-\bar v_j(d_j^-)\le v_j\le\bar v_j(d_j^+)\)
  & \constraintlabel{joint limits}\\
& \(|n_s^\top v|\le\sqrt{2}\,v_{\max}\,r(\theta)\)
  & \constraintlabel{shoulder pole}
\end{tabular}
\end{equation}

Here \(v\in\mathbb{R}^7\) are the joint velocities and \(v^{-}\) the previous command, \(v_{\max}=180\)~°/s is the velocity limit of every joint, the first three constraints hold for each joint \(j=1,\dots,7\), \(J_b(q)\) is the flange body Jacobian and \(V^{*}\) the target flange twist with weight \(W\), and \(J_\psi\) and \(\dot\psi^{*}\) are the Jacobian and target rate of the elbow swivel angle \(\psi\). The elbow-joint term \(w_\beta(\sigma)(v_4-\dot\beta^{*})^2\) and the damping \(\lambda(\sigma)\) are scheduled by \(\sigma\), a measure of proximity to the shoulder singularity. \(\Delta t=8.33\)~ms is one tick, \(a_j\) the acceleration limit of joint \(j\), and \(d_j^{\pm}\) its remaining distance to the upper and lower limit; \(\bar v_j(d)=a_j\bigl(\sqrt{\Delta t^{2}+2d/a_j}-\Delta t\bigr)\) is the fastest velocity from which joint \(j\) can still stop within \(d\). The direction \(n_s\) and the factor \(r(\theta)\) bound the counter-rotation of J1 and J3 near the shoulder pole. All constraints are linear in \(v\), so each update is a single QP.

The objective tracks the flange pose and swings the elbow toward the operator's upper arm, with the elbow parameterized by its swivel angle as in arm-angle methods for redundancy resolution \cite{shimizu2008inverse}. Velocity, acceleration and joint limits are hard constraints, and the limits are written so that each joint can always brake before reaching them. By incorporating these constraints directly into the QP, we avoid the additional tracking delay that post-processing filters and rate limiters can introduce. The shoulder's algorithmic singularity \cite{chiaverini1997singularity} is avoided by shaping the elbow reference rather than by switching task weights. On replay of real teleoperation recordings, the solver produces no shoulder flips, stalls or infeasible solves.

\subsection{Robustness}

With no filter to absorb bad input, abnormal conditions are handled before they can become commands. If the command stream stops, a 0.25~s watchdog holds the arm in place. A degraded wrist tracker is dropped after 0.25~s. After a stream interruption, the command blends from the held pose back to the target over 1.5~s. Out-of-reach targets get the closest feasible step instead of a rejected frame.

\section{Demo and Engineering Practice}\label{sec:demo}

While the bag is in the air, the policy keeps looking and keeps re-planning, and each new plan picks up from the motion already under way.

\subsection{Sandbag throw and catch}

The policy is built on \(\pi_{0.5}\)~\cite{pi05} with a HybridFlow action expert~\cite{hybridflow} and trained for the sandbag task alone, on demonstrations collected with the teleoperation system of \secref{sec:data}. It runs on a single NVIDIA RTX~5090 GPU and returns a fresh plan about 60 times per second (\figref{fig:frames}).

In the earlier task evaluation, the policy ran continuously for long periods. Across all 32 runs with that deployed policy, 5 hours 25 minutes in total, the robot caught 23,352 of 23,414 throws (99.7\%). In one continuous run of 3 hours 11 minutes with no human intervention, it caught 14,282 of 14,287 throws (99.97\%); of the other five, three were misses and two fell in short gaps of the recording. After a miss, the policy picks the bag up from the table on its own and resumes throwing; it recovered from all three misses in that run, throwing again about 2.3~s after the bag landed. Each throw counts once, and a catch means the receiving hand holds the bag for at least 100~ms. Of the three misses, one was a low throw that did not reach the receiving hand, and two grazed the receiving hand or reached its catch zone but were not held.
For comparison, our best earlier model, which re-planned at 30~Hz, caught 63 of 105 throws (60\%) over 14 short runs, the longest under three minutes.

\Needspace{15\baselineskip}
\noindent\textbf{Training data and execution rates.}
In a separate experiment, we trained two policies on the same demonstrations sampled at 60~Hz and 30~Hz, respectively (\tabref{tab:sandbag-rates}). At a fixed execution rate of 30~Hz, the catch rate was 1.82 percentage points higher with 60~Hz training data than with 30~Hz data (99.23\% vs. 97.41\%). For the policy trained on 60~Hz data, the observed catch rates differed by only 0.03 percentage points between the two execution rates.

\begin{reporttable}{tab:sandbag-rates}{On-robot sandbag catch rates by training data sampling rate and action execution rate}
\begin{tabularx}{\linewidth}{@{}YYYYr@{}}
\reporttoprule
\thead{Training data} & \thead{Execution} & \thead{Duration} & \thead{Catches / throws} & \thead{Catch rate}\\
\reportmidrule
60~Hz & 60~Hz & 40~min & 2,235 / 2,253 & 99.20\%\\
60~Hz & 30~Hz & 53~min & 3,351 / 3,377 & 99.23\%\\
30~Hz & 30~Hz & 39~min & 2,440 / 2,505 & 97.41\%\\
\reportbottomrule
\end{tabularx}
\tablenote{Execution rate refers to the policy action schedule. Each row covers a separate test window. The 32-run evaluation above is reported separately.}
\end{reporttable}

\Needspace{9\baselineskip}
\subsection{Deployed latency on real robots}\label{sec:deployed-latency}

\begin{figure}[!htb]
\centering
\includegraphics[width=\linewidth]{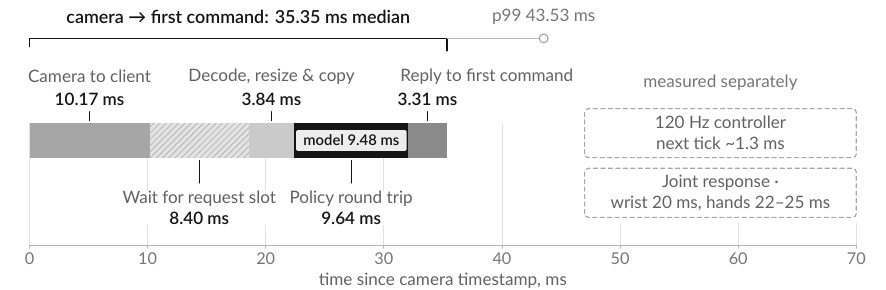}
\caption{Latency budget on the robot during the timed Rust deployment, along the left-wrist camera path. Bars show per-request P50 segment times (camera to client 10.17~ms, wait for request slot 8.40~ms, parallel decode/resize and shared-memory copy 3.84~ms, policy round trip 9.64~ms with 9.48~ms model execution, and reply to first command 3.31~ms); the end-to-end P50 of 35.35~ms and P99 of 43.53~ms are measured per request. Dashed boxes show the controller tick and joint response, measured separately (\secref{sec:data} and the sandbag runs). The 9.48~ms model time includes the custom fused operators and single-graph replay of \secref{sec:operator-opt}, compared with 12.72~ms without them in \secref{sec:hybridflow}.}\label{fig:budget}
\end{figure}

\figref{fig:budget} follows one observation from the left-wrist camera to the first command that uses it during the timed Rust deployment (717.15~s of active control, 43,009 paired plans): P50~35.35~ms and P99~43.53~ms, of which the policy round trip takes 9.64~ms (9.48~ms of model execution). \tabref{tab:rust-deployment-timing} reports the full latency breakdown across all three cameras; measured from the oldest of the three camera frames in each plan, the P50 latency to first command is 41.69~ms and the P99 is 49.81~ms.

\begin{reporttable}{tab:rust-deployment-timing}{On-robot latency breakdown for the timed Rust deployment on one RTX~5090 (all times in milliseconds)}
\begin{tabularx}{\linewidth}{@{}Yrrr@{}}
\reporttoprule
\thead{Measurement} & \thead{Samples} & \thead{P50 (ms)} & \thead{P99 (ms)}\\
\reportmidrule
Model execution & 43,011 & 9.48 & 9.59\\
Server processing & 43,011 & 9.49 & 9.60\\
Client round trip & 43,011 & 9.64 & 9.95\\
\reportmidrule
Head image to first command & 43,009 & 39.00 & 49.77\\
Left-wrist image to first command & 43,009 & 35.35 & 43.53\\
Right-wrist image to first command & 43,009 & 35.33 & 43.51\\
Oldest input image to first command & 43,009 & 41.69 & 49.81\\
\reportbottomrule
\end{tabularx}
\tablenote{Measured over 717.15~s of active policy control. Camera rows pair the input frames and the first published command by plan ID, including image age at selection, preprocessing, inference, and the wait for the control loop to publish. Physical actuator response is measured separately.}
\end{reporttable}

\subsection{MPC tracking preserves velocity peaks}
\label{sec:mpc-peaks}
A chunk is a plan, not a command. Every tick the policy returns a short trajectory of future joint
targets, and the client has to turn the chunks it currently holds into one target for that tick. The
baseline averages the newest $K=24$ chunks tick by tick. Averaging is a low-pass filter on the
trajectory: where consecutive chunks disagree about timing---and they disagree most at the fastest
part of a swing---the mean lags the plan, and the commanded speed flattens exactly where it should
peak. For a throw, that is the worst place to lose speed, because the peak of the upward flange speed
is what decides whether the object leaves the hand.

Tracking MPC replaces the average with a small optimization. Each tick we solve a quadratic program
over the plan's time index. The program has a handful
of variables and a horizon of a few ticks; it is solved inside the 16.7\,ms budget of a tick, so it
adds no latency and no perceptible load. What comes out is the plan's reference at the matched phase
together with its velocity, so the command follows the plan's speed profile instead of blending
neighboring plans into a slower one.

We compare the two on the robot. Both waves use the same policy, the same chunk length and the same
form ($K=24$, release alignment off, raw chunks recorded); only the file that says how chunks are
consumed differs. The baseline covers 18 segments (950\,s, 314 throws), tracking MPC 7 segments
(374\,s, 316 throws). For every throw we take the peak of the commanded upward flange speed and
divide it by the peak the contributing chunks ask for (the median of each chunk's own peak); a ratio
of one means the swing went out as planned.

\begin{figure}[!ht]
\centering
\includegraphics[width=1.0\linewidth]{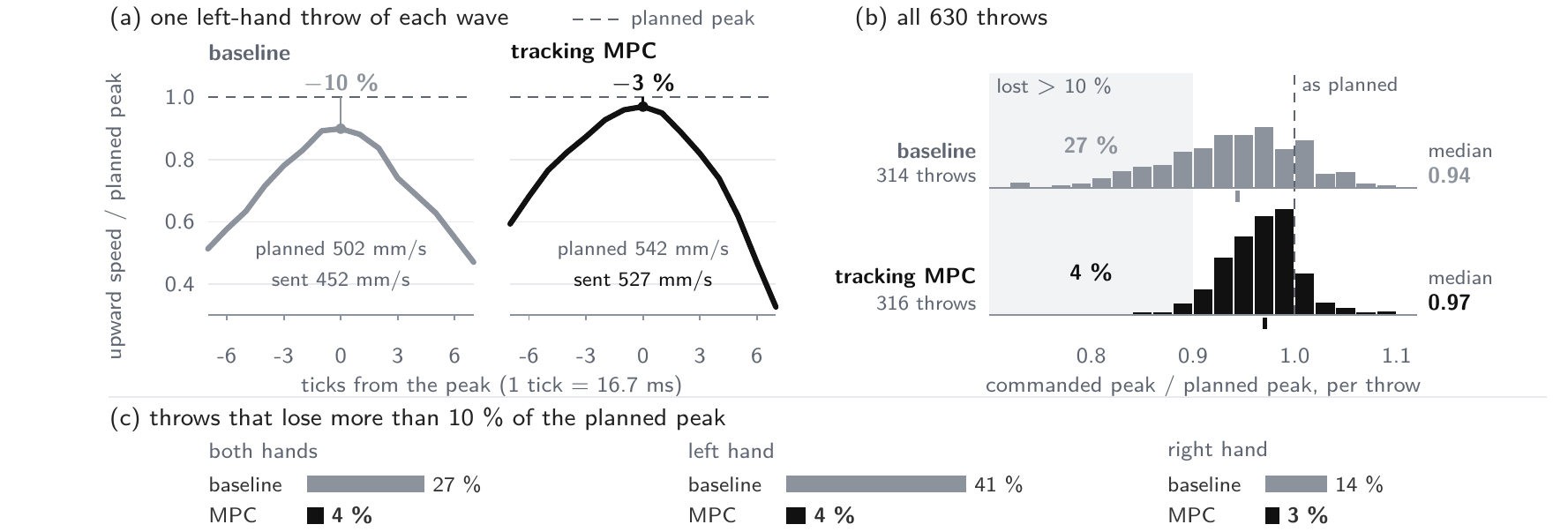}
  \caption{Tracking MPC preserves the peak of a throw. Speeds are the upward speed of the flange, as a
  share of the peak the contributing chunks ask for (median of each chunk's own peak; dashed line).
  (a)~One left-hand throw of each wave, aligned at its peak. Averaging the 24 newest chunks flattens
  the top of the swing; tracking MPC follows it. (b)~All throws of both waves (314 baseline, 316 MPC):
  share of throws per bin of $0.02$, median marked under each row; the shaded region holds the throws
  that lose more than $10\%$. (c)~Share of throws that lose more than $10\%$ of the peak, for both
  hands together and for each hand.}
  \label{fig:mpc-peaks}
\end{figure}

\figref{fig:mpc-peaks}a shows a typical left-hand throw of each wave, normalized by its planned
peak and aligned at the peak. The baseline flattens the top of the swing and sends $452$\,mm/s where
the chunks ask for $502$\,mm/s ($-10\%$); MPC follows the profile and sends $527$ of $542$\,mm/s
($-3\%$). \figref{fig:mpc-peaks}b collects all throws. With the baseline the median retention is
$0.94$ and one throw in four loses more than $10\%$ of its peak; with MPC the distribution moves up
against the plan, the median is $0.97$ and only $4\%$ of throws lose more than $10\%$.
\figref{fig:mpc-peaks}c splits this by hand. The gain is largest on the left hand, where the
baseline was worst: the median rises from $0.91$ to $0.97$, and the share of throws losing more than
$10\%$ drops from $41\%$ to $4\%$. On the right hand the baseline was already close to the plan; MPC
leaves its median essentially unchanged ($0.975$ vs.\ $0.970$) but narrows the spread across throws
(standard deviation $0.077$ to $0.062$), so fewer throws fall short ($14\%\to3\%$ lose more than
$10\%$). The throws kept being caught about as often (right hand $87\%\to94\%$, left hand
$99\%\to98\%$), although the two waves were recorded at different lengths and pacing and so are not
a controlled comparison of success.

\subsection{Engineering practice}

\begin{itemize}
\item \textbf{Serve with one CUDA graph per prefix length.} The policy is served with one precompiled CUDA graph for each possible number of committed actions, from zero to six; in practice, one or two (39.1\% with one and 60.9\% with two in the timed Rust run).
\item \textbf{Search kernels within accuracy bounds, then pin them.} We treat kernel selection as a search: for the deployed model, we look for the fastest of the GPU kernels, matrix-multiplication algorithms, and numerical precision within two accuracy bounds, and then pin the result so that a pinned run always uses exactly the same kernels.
Kernels and pinned algorithms must reproduce the reference outputs bit for bit at the deployed precision; for the deployed policy we verified this across repeated launches and on two machines.
A precision must keep the motion roughness within each chunk within 10\% of BF16: the full FP8 model misses this bound, while an FP8 backbone with a BF16 action expert stays well within it; this is the precision we deploy.
Across the full deployed model, the custom fused operators and single-graph replay lowered P50 model execution time from 12.72~ms to 9.48~ms (\secref{sec:operator-opt}).
\item \textbf{Keep each model's configuration with it.} Every deployed model carries its own configuration, which is checked before the system starts.
\item \textbf{Lead the hands.} During sandbag execution, the hands lag their commands by
approximately \mbox{22--25~ms}. To compensate for this delay,
hand commands are issued one to two action steps ahead.
\item \textbf{Switch each optimization independently.} We kept independent switches for each optimization and added checks on input shapes and runtime conditions. This lets us validate and roll back each change on its own.
\end{itemize}

\section{Conclusion and Outlook}\label{sec:conclusion}

Speed is not a luxury on top of intelligence; it is part of it. Gravity stops for no one~\cite{zeng2026commonsense}: a thrown bag gives the controller about a third of a second. On a single RTX~5090, we ran a vision--language--action model in a 60~Hz closed loop, with every process on one clock, a round trip of 9.64~ms, and a control chain fast enough to deliver the plans; trained with supervised fine-tuning alone, the policy caught 23,352 of 23,414 throws. Streaming inference is becoming the field's default, in robotics~\cite{pi07,flashvla} and beyond~\cite{openai2026skydive}, and real-time responsiveness is a component of intelligence, not an engineering detail.

We expect that large models will replan at higher and higher frequencies~\cite{chen2025fastinslow}. We see 60~Hz as the point where hardware and the model meet: it is a rate that cameras can deliver in real time, and we observe that beyond it, a higher replanning frequency brings little additional expressiveness to the actions. So the high-rate advantage of a small policy---$\pi_{0.5}$ included---will not last once hardware and architectures catch up. Frequency is not the only difference: reinforcing a large model directly is expensive. We therefore expect two things to happen: small policies will be reinforced at high rate, and their capabilities will be distilled into large models, carrying that robustness into deployment. We believe that this is how dexterous manipulation will end up: in a single unified model that reasons and acts in the same loop, with the robustness of many cheap rollouts distilled into it.

\section*{Contributors}
Zhenchen Dong, Qiuyou Lian, Zaiyang Liu, Yide Liu

\medskip
\noindent{\color{inktwo}Corresponding author: Yide Liu
(\href{mailto:liu.yide@wuji.tech}{\textcolor{inktwo}{liu.yide@wuji.tech}})}

\clearpage
\pdfbookmark[0]{References}{report-references}
\bibliographystyle{unsrtnat}
\bibliography{refs}

\begin{thebibliography}{18}
\providecommand{\natexlab}[1]{#1}
\providecommand{\url}[1]{\texttt{#1}}
\expandafter\ifx\csname urlstyle\endcsname\relax
  \providecommand{\doi}[1]{doi: #1}\else
  \providecommand{\doi}{doi: \begingroup \urlstyle{rm}\Url}\fi

\bibitem[Zeng and {Generalist Team}(2026)]{zeng2026commonsense}
A.~Zeng and {Generalist Team}.
\newblock {The Dark Matter of Robotics: Physical Commonsense}.
\newblock \url{https://generalistai.com/blog/physical-commonsense}, 2026.
\newblock Generalist AI blog.

\bibitem[{Physical Intelligence} et~al.(2025){Physical Intelligence}, Black,
  Brown, Darpinian, Dhabalia, Driess, Esmail, Equi, Finn, Fusai, et~al.]{pi05}
{Physical Intelligence}, K.~Black, N.~Brown, J.~Darpinian, K.~Dhabalia,
  D.~Driess, A.~Esmail, M.~Equi, C.~Finn, N.~Fusai, et~al.
\newblock {$\pi_{0.5}$: a Vision-Language-Action Model with Open-World
  Generalization}, 2025.
\newblock URL \url{https://arxiv.org/abs/2504.16054}.

\bibitem[Li et~al.(2026)Li, Tang, and Liu]{flashvla}
Z.~Li, J.~Tang, and Z.~Liu.
\newblock {FlashVLA: Streaming Action Decoding for Fast and Asynchronous VLA
  Inference}, 2026.
\newblock URL \url{https://arxiv.org/abs/2608.27384}.

\bibitem[{Physical Intelligence} et~al.(2026)]{pi07}
{Physical Intelligence} et~al.
\newblock {$\pi_{0.7}$: a Steerable Generalist Robotic Foundation Model with
  Emergent Capabilities}, 2026.
\newblock URL \url{https://arxiv.org/abs/2604.15483}.

\bibitem[Dong et~al.(2026)Dong, Chen, Fu, Wu, Wu, Yu, Yu, and Liu]{hybridflow}
Z.~Dong, F.~Chen, J.~Fu, J.~Wu, Q.~Wu, S.~Yu, H.~Yu, and Y.~Liu.
\newblock {HybridFlow: A 2-NFE Generative Policy for Real-Time Robotic
  Manipulation}, 2026.
\newblock URL \url{https://arxiv.org/abs/2602.13718v2}.
\newblock v2, 2026-09-20.

\bibitem[Su et~al.(2026)Su, Chen, Li, Guo, and Lv]{flashrt}
L.~Su, D.~Chen, J.~Li, K.~Guo, and T.~Lv.
\newblock {FlashRT-PAI: Fast Kernels Are Not Fast Pipelines for Physical AI},
  2026.
\newblock URL \url{https://arxiv.org/abs/2610.24349}.
\newblock Code: \url{https://github.com/flashrt-project/FlashRT}.

\bibitem[Black et~al.(2025{\natexlab{a}})Black, Galliker, and Levine]{rtc}
K.~Black, M.~Y. Galliker, and S.~Levine.
\newblock {Real-Time Execution of Action Chunking Flow Policies},
  2025{\natexlab{a}}.
\newblock URL \url{https://arxiv.org/abs/2506.07339}.

\bibitem[Black et~al.(2025{\natexlab{b}})Black, Ren, Equi, and
  Levine]{training-rtc}
K.~Black, A.~Z. Ren, M.~Equi, and S.~Levine.
\newblock {Training-Time Action Conditioning for Efficient Real-Time Chunking},
  2025{\natexlab{b}}.
\newblock URL \url{https://arxiv.org/abs/2512.05964v2}.

\bibitem[{rhoyn}(2026)]{rhoyn-teleop-latency}
{rhoyn}.
\newblock {teleop-hands-latency-analysis}.
\newblock \url{https://github.com/rhoyn/teleop-hands-latency-analysis}, 2026.
\newblock GitHub repository.

\bibitem[Geng et~al.(2025)Geng, Deng, Bai, Kolter, and He]{meanflow}
Z.~Geng, M.~Deng, X.~Bai, J.~Z. Kolter, and K.~He.
\newblock {Mean Flows for One-step Generative Modeling}, 2025.
\newblock URL \url{https://arxiv.org/abs/2505.13447}.

\bibitem[Xiong et~al.(2026)Xiong, Fang, Huang, Yamazaki, Zhang, and
  Gan]{xiong2026extremcontrol}
Z.~Xiong, L.~Fang, J.~Huang, K.~Yamazaki, H.~Zhang, and C.~Gan.
\newblock {ExtremControl: Low-Latency Humanoid Teleoperation with Scaled
  Velocity Feedforward}.
\newblock \emph{arXiv:2602.11321}, 2026.
\newblock URL \url{https://arxiv.org/abs/2602.11321v4}.

\bibitem[Lynch and Park(2017)]{lynch2017modern}
K.~M. Lynch and F.~C. Park.
\newblock \emph{{Modern Robotics: Mechanics, Planning, and Control}}.
\newblock Cambridge University Press, 2017.

\bibitem[Tedrake(2024)]{tedrake2024manipulation}
R.~Tedrake.
\newblock \emph{{Robotic Manipulation: Perception, Planning, and Control}}.
\newblock Course notes for MIT 6.4210, 2024.
\newblock URL \url{https://manipulation.csail.mit.edu}.

\bibitem[Bambade et~al.(2022)Bambade, El-Kazdadi, Taylor, and
  Carpentier]{bambade2022proxqp}
A.~Bambade, S.~El-Kazdadi, A.~Taylor, and J.~Carpentier.
\newblock {PROX-QP: Yet another Quadratic Programming Solver for Robotics and
  beyond}.
\newblock In \emph{Robotics: Science and Systems (RSS)}, 2022.

\bibitem[Shimizu et~al.(2008)Shimizu, Kakuya, Yoon, Kitagaki, and
  Kosuge]{shimizu2008inverse}
M.~Shimizu, H.~Kakuya, W.-K. Yoon, K.~Kitagaki, and K.~Kosuge.
\newblock {Analytical inverse kinematic computation for 7-DOF redundant
  manipulators with joint limits and its application to redundancy resolution}.
\newblock \emph{IEEE Transactions on Robotics}, 24\penalty0 (5), 2008.

\bibitem[Chiaverini(1997)]{chiaverini1997singularity}
S.~Chiaverini.
\newblock {Singularity-robust task-priority redundancy resolution for real-time
  kinematic control of robot manipulators}.
\newblock \emph{IEEE Transactions on Robotics and Automation}, 13\penalty0 (3),
  1997.

\bibitem[{OpenAI}(2026)]{openai2026skydive}
{OpenAI}.
\newblock {Introducing Skydive: Real-Time Computer Use in ChatGPT}.
\newblock OpenAI blog, December 14, 2026; reported by Mashable,
  \url{https://mashable.com/tech/openai-launches-skydive-faster-way-to-use-chatgpt},
  2026.

\bibitem[Chen et~al.(2025)Chen, Liu, Gu, Liu, Zhang, Li, He, Guo, Fu, Zhang,
  and Heng]{chen2025fastinslow}
H.~Chen, J.~Liu, C.~Gu, Z.~Liu, R.~Zhang, X.~Li, X.~He, Y.~Guo, C.-W. Fu,
  S.~Zhang, and P.-A. Heng.
\newblock {Fast-in-Slow: A Dual-System Foundation Model Unifying Fast
  Manipulation within Slow Reasoning}, 2025.
\newblock URL \url{https://arxiv.org/abs/2506.01953}.
\newblock NeurIPS 2025.

\end{thebibliography}
\end{document}